\documentclass[10pt,twocolumn,letterpaper]{article}

\usepackage[pagenumbers]{cvpr} 
\usepackage{verbatim}

\usepackage{pifont}
\usepackage{multirow}
\usepackage{booktabs,multirow,graphicx,subcaption,tabularx}

\usepackage{multicol}
\usepackage{colortbl}
\usepackage{tikz}

\newcommand{\methodname}{HOIDirector\xspace}

\definecolor{cvprblue}{rgb}{0.21,0.49,0.74}
\usepackage[breaklinks,colorlinks,allcolors=cvprblue]{hyperref}

\def\confName{CVPR}
\def\confYear{2027}

    \title{HOIDirector: Unified Co-Generation of Motion and Videos\\ for Hand–Object Interaction}

\author{
David Romero$^{1}$ \quad
Alexander Pondaven$^{2}$ \quad
Viacheslav Iablochnikov$^{1}$ \quad
Fabio Pizzati$^{1}$ \quad
Ivan Laptev$^{1}$\\
$^{1}$MBZUAI \qquad
$^{2}$University of Oxford\\
{\small\url{https://daromog.github.io/HOIDIRECTOR}}
}

\begin{document}

\twocolumn[{%
\renewcommand\twocolumn[1][]{#1}%
\maketitle
\begin{center}
    \centering
    \captionsetup{type=figure}
    \vspace{-10px}
    \includegraphics[width=\textwidth]{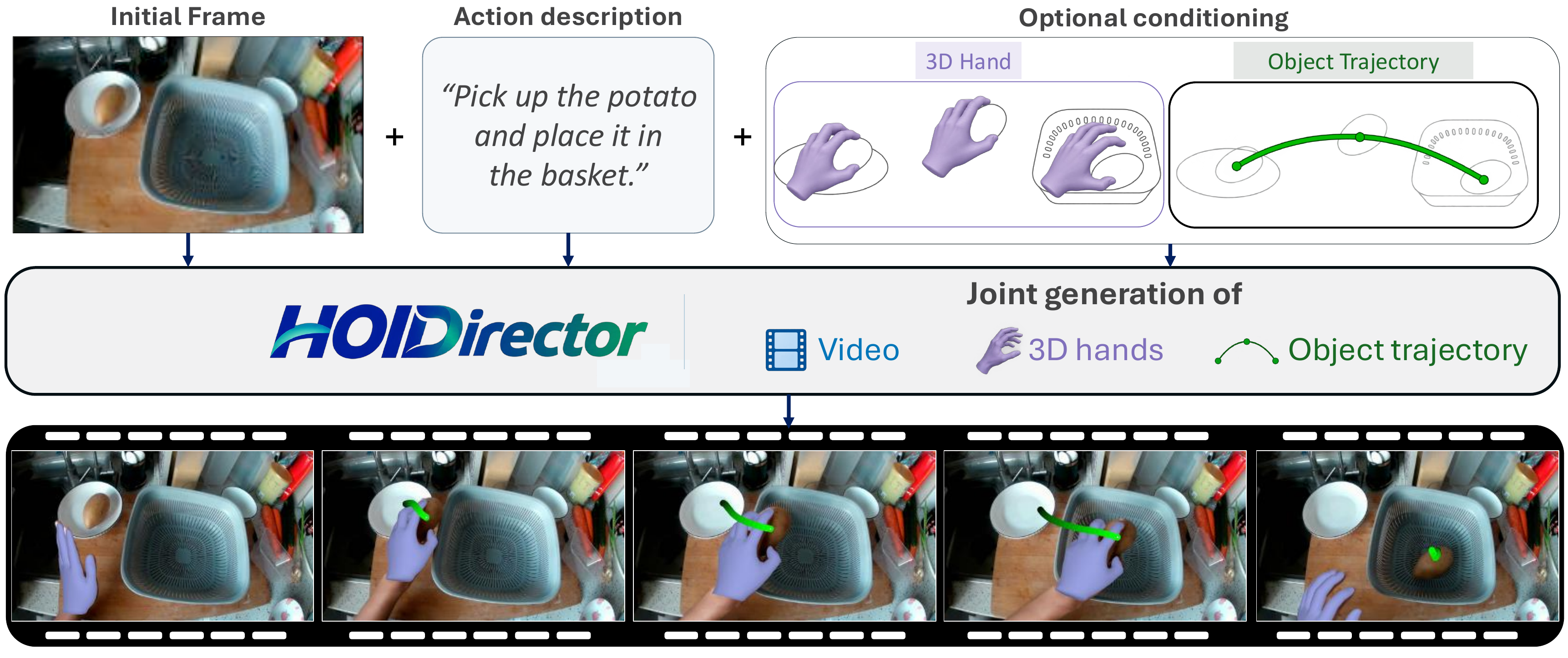}
    \captionof{figure}{\textbf{\methodname} is a multimodal diffusion transformer taking as input an initial frame and desired action, with optional control on 3D hand positions or desired object trajectory. It synthesizes jointly the video, 3D hand motion, and object trajectory of the desired action, exploiting a shared representation on all the three modalities.}
    \label{fig:teaser}
\end{center}%
}]

\begin{abstract}
Video diffusion models synthesize complex and visually-compelling dynamical scenes, but extending their capabilities beyond pixels requires generating explicit motion that faithfully matches the video. Such co-generation could power animation engines and provide structured demonstrations for embodied AI.
In particular, generation of dexterous manipulations could resolve the data scarcity problem in Human-Object Interaction (HOI), yet the alignment between generated actions and their visual appearance remains challenging. To this end, we introduce \methodname, a framework that learns a joint representation of videos, 3D hand motion, and 2D trajectories of manipulated objects within a pretrained video diffusion transformer. These complementary modalities describe the visual context, hand articulation, and visible effects of an interaction. To learn their correspondences, we introduce a dedicated cross-modal attention head that associates hand and object tokens with their corresponding video regions. 
We further introduce conditional RoPE biasing, 
and augment action tokens with positional encodings of corresponding video patches. 
Together, these mechanisms encourage cross-modal alignment during joint and conditional generation. 
Experiments show that \methodname reliably generates all three modalities, outperforms evaluated baselines in both conditional and joint generation, and achieves the best alignment between videos and 3D hand motion. Code and models will be open-sourced.
\end{abstract}    
\vspace{-15pt}
\section{Introduction}
\label{sec:introduction}

Trained on large video collections, video diffusion models can now synthesize detailed, temporally coherent scenes from text descriptions~\cite{hacohen2026ltx2efficientjointaudiovisual, wu2025hunyuanvideo15technicalreport,gao2025seedance10exploringboundaries}. In contrast, progress in generating explicit motion has been slower, particularly for hand–object interactions, where  annotations of both 3D hand motion and object trajectories are scarce and hard to obtain in practice. Generating video and motion together could provide controllable demonstrations of human manipulation for embodied AI. Given a desired path for a cup, for example, a model could generate the 3D motion of a hand moving the cup along that path and a video of the interaction. Such demonstrations could support robot policy training across diverse scenes and language instructions by linking what a learner sees to how the hand moves and how the object responds. For these demonstrations to be useful, however, the hand and object motion must agree with what the video shows in each frame.


Recent work takes a step toward this goal by jointly generating 3D hand motion and video~\cite{sun2026handworld, wang2026unifiedvideoactionjointdenoising}, yet generated hand poses can still differ substantially from those visible in the corresponding frames. Achieving closer alignment calls for a joint model that explicitly learns how the hand’s 3D motion is reflected in its appearance throughout the video.
%
%
To this end, we introduce {\bfseries \methodname}, a framework that jointly generates video, 3D hand motion, and 2D object trajectories within a pretrained video diffusion transformer. The hand motion describes how an action is performed, while the object trajectory captures its visible effect by tracing how the object moves in the image plane. HOIDirector processes video and action tokens in a shared network, allowing motion generation to draw on the transformer’s pretrained visual prior. To improve alignment across the three modalities, we introduce two mechanisms that link hand and object tokens to their corresponding regions in the video.
%

The first mechanism teaches the model which video regions correspond to each action token. We use projected hand joints and object positions from clean training annotations to supervise a dedicated cross-modal attention head. These annotations provide spatial targets even when the model denoises video, hand motion, and object trajectories jointly. The second mechanism, conditional RoPE biasing, uses known spatial correspondences to guide generation. When hand or object locations are supplied as a condition, we give the associated action tokens the same rotary positional encodings as the video patches at those locations.


To reinforce these cross-modal correspondences, we randomly alternate between joint and conditional generation during training. In the joint setting, \methodname generates the video, 3D hand motion, and 2D object trajectory together. In the conditional setting, we supply one of these modalities and train the model to predict the other two. Together, these tasks help the model learn a shared representation of how the hand moves, how the object responds, and how both appear in the video.


In our experiments, \methodname reliably generates video, 3D hand motion, and 2D object trajectories and achieves the strongest alignment across these modalities among the methods evaluated. It outperforms the baselines both when generating all three modalities jointly and when using one modality to guide the generation of the other two.
In summary we propose the following contributions:


\begin{itemize}
    \item We introduce \methodname, a unified diffusion transformer (DiT) that jointly generates video, 3D hand motion, and 2D object trajectories for hand–object interactions.

    \item We propose a supervised cross-modal attention head that  associates hand and object tokens with their corresponding video patches, boosting cross-modal understanding.

    \item We use a conditional RoPE bias that utilizes known action locations to spatially align motion conditioning with video generation, improving generation coherence between modalities.
\end{itemize}
\section{Related works}
\paragraph{Conditional Generation.}
Controllable video generation methods ~\cite{zhang2023addingconditionalcontroltexttoimage,shi2024motioni2vconsistentcontrollableimagetovideo, wang2024boximatorgeneratingrichcontrollable, hu2021loralowrankadaptationlarge, DBLP:conf/nips/00010ZF0LTCX0L24} use spatial and temporal cues to specify how subjects and objects move within a scene. With the raise of world models, action-conditioned video generation has emerged as a way to model how a scene evolves in response to an action. Among the various available forms of control, trajectory-based methods ~\cite{hsinying2026motimotionmotioncontrolledvideogeneration, wu2025video,zhang2025tora2motionappearancecustomized} offer a common way to guide actions and general scene motion
~\cite{zhang2026vhoicontrollablevideogeneration,chu2025wanmovemotioncontrollablevideogeneration}, but trajectories alone provide limited control over details such as hand articulation.
Recent methods represent actions more explicitly using hand masks
~\cite{li2025mask2ivinteractioncentricvideogeneration, li2025handihandcentrictextandimageconditioned}, skeletons ~\cite{wang2025preciseactiontovideogenerationvisual,hao2026egosim,gao2026lomelearninghumanobjectmanipulation} or MANO hand parameters~\cite{gao2025PAM, wang2026hand2worldautoregressiveegocentricinteraction}.
Many of these methods use a cascaded pipeline that estimates or receives motion before video synthesis and keeps it fixed throughout generation. Errors in the motion estimate can therefore propagate to the video without an opportunity for correction. \methodname jointly models egocentric video, 3D hand motion, and object trajectories, allowing hand and object motion to guide video synthesis while the evolving video helps refine the motion estimates.

\vspace{-8pt}
\paragraph{Joint Video and Motion Generation.}

Joint video and motion generation aims to synthesize a video together with an explicit motion sequence describing the same event. This approach has been explored for human motion ~\cite{zhao2026comovi, yang2025echomotion,rotstein2026jointscameraactioncogenerating} and hands~\cite{NEURIPS2025_6f08ce5b, wang2026unifiedvideoactionjointdenoising,sun2026handworld}. HandWorld~\cite{sun2026handworld} 
uses separate action and video diffusion transformers with a shared cross-domain conditioning network, allowing it to generate video from MANO hand motion or hand motion from video.
Donk~\cite{wang2026unifiedvideoactionjointdenoising} focuses on synthesizing data by jointly denoising action and video. \methodname uses a single diffusion transformer for video, 3D hand motion, and 2D object trajectories. The same backbone can be used to perform full and conditional generation within the same DiT backbone.

\vspace{-8pt}
\paragraph{Egocentric World Models.}
Egocentric World Models predict how a scene evolves from an agent's first-person perspective. During manipulation, changes in the observed scene depends on the physical interaction between the hands and the objects they manipulate. Recent studies have explored synthesizing egocentric videos from multiple input signals ~\cite{bagchi2026walkpaintingsegocentricworld, gao2026lomelearninghumanobjectmanipulation, hao2026egosim, zhang2025egocentricpredictivemodelconditioned,wang2026hand2worldautoregressiveegocentricinteraction, chen2026handsonworldunconstrainedegocentricvideo}. LOME~\cite{gao2026lomelearninghumanobjectmanipulation} takes a reference image and a sequence of 
body and hand poses as input and predicts the visual consequences of the specified action. 
EgoSim~\cite{hao2026egosim} additionally maintains an explicit 3D scene representation, which it 
updates as interactions unfold across successive video segments. Commonly, in these settings, the future hand 
motion is supplied. Our model also supports a complementary task: given a desired object trajectory, it generates both the 3D hand motion needed to move the object along that path and the corresponding egocentric video. This allows users to specify the intended outcome of a manipulation without prescribing how the hand should execute it.\looseness=-1

\label{sec:related}

\begin{figure*}
    \centering
    \includegraphics[width=\linewidth]{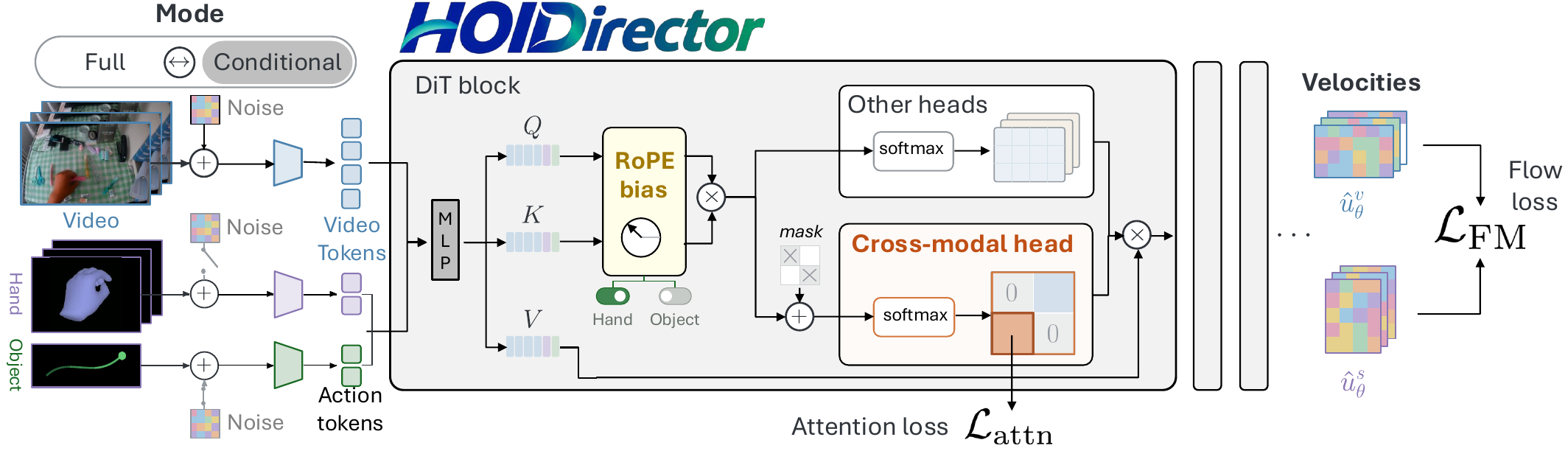}
    \caption{\textbf{\methodname overview.} We learn to denoise simultaneously videos and actions happening in the video, in the form of a 3D hand and of the object trajectory. We train on both full and conditional denoising, using a RoPE bias on conditional modalities to help bind cross-modal signal. We also employ a dedicated supervised cross-modal head, to improve communication across associated information across modalities. Input image and prompt are omitted for simplicity.}
    \label{fig:pipeline}
\end{figure*}
\section{Method}
\label{sec:method}
We introduce \methodname, which adapts a video diffusion transformer (DiT) to jointly generate videos, 3D hand motion, and 2D object trajectories, representing a given instruction for hand-object interaction. Joint modeling aims to improve interaction consistency by linking hand articulation and object displacement to their visual context. In all cases, we assume to work in an image-to-video setup, with an input image and prompt describing one action. We present the architecture and attention supervision (Sec.~\ref{sec:mm-architecture}), generation modes (Sec.~\ref{sec:mm-modes}), and training and inference (Sec.~\ref{sec:mm-inference}). Our pipeline is illustrated in Figure~\ref{fig:pipeline}.

\subsection{Architecture}
\label{sec:mm-architecture}

\paragraph{Multi-modal modeling.}
We model a hand--object interaction through its appearance in video and an explicit representation of the hand motion and object trajectory. Let $x_0=(v,s)$ denote a paired training sample, where $v$ is the video latent. We define $s$ as the \textit{action representation}, i.e. the representation of the hand-object interation in the scene. More in details, $s$ contains the 3D hand pose and shape in MANO parameters~\cite{MANO:SIGGRAPHASIA:2017}, together with the object's 2D trajectory. We also generate the camera parameters so that the 3D hand joints can be projected into the generated video, and a visibility token, indicating when the hand is visible. We start from a DiT pretrained on generic videos and use its learned video prior for joint generation. The backbone consists of a sequence of transformer blocks with multi-head self-attention, which we adapt below to relate motion to its appearance in the video. We train with flow matching~\cite{lipman2023flow} to generate videos and their action representations jointly. So, we sample a flow time $t$ and Gaussian noise $\epsilon$ of the same shape as $x_0$, giving the noisy input and target velocity
\begin{equation}
    x_t=(1-t)x_0+t\epsilon,
    \qquad u=\epsilon-x_0.
    \label{eq:mm-flow}
\end{equation}

To jointly generate a video and its action representation, the DiT must relate the video patches to the action they depict. Its pretrained patch embedding already maps the video latent to a sequence $V_t$ of tokens of width $D$. For each modality $m$ (3D hand or object trajectory) in $s$, we collect its inputs as rows of $A_t^m\in\mathbb R^{N_m\times d_m}$ and learn a projection $P_m\in\mathbb R^{d_m\times D}$ to the video token width,
\begin{equation}
    S_t^m=A_t^mP_m\in\mathbb R^{N_m\times D}.
    \label{eq:mm-motion-tokens}
\end{equation}
The rows of $S_t^m$ are the \emph{action tokens} for modality $m$. We concatenate them across modalities to form the action token sequence $S_t$, then append $S_t$ to the video tokens $V_t$ to obtain $Z_t=[V_t,S_t]$. As in MM-DiT~\cite{shin2025exploringmultimodaldiffusiontransformers}, multimodal self-attention lets video and action tokens attend to each other. We use the same pretrained query, key, and value projections for all tokens in $Z_t$. We assign rotary positional embeddings (RoPE)~\cite{su2021roformer} to both token groups and fine-tune the denoiser to predict their velocities in one forward pass,
\begin{equation}
    \hat u_\theta=F_\theta(Z_t,t).
    \label{eq:mm-prediction}
\end{equation}
For each generated modality $m$, we compare its prediction with the corresponding component of the flow target,
\begin{equation}
    \mathcal L_{\mathrm{FM}}^m
    =\mathcal L_{\mathrm{MSE}}(\hat u_\theta^{\,m},u^m).
    \label{eq:mm-per-modality}
\end{equation}

\begin{figure}
    \centering
    \includegraphics[width=\linewidth]{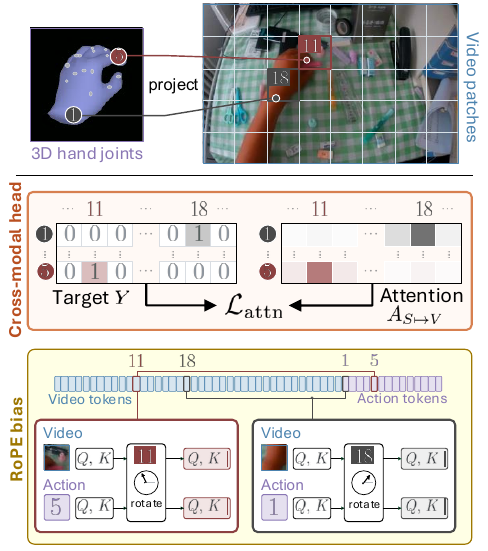}
    \caption{\textbf{Cross-modal contributions for 3D hands.} 3D hands joint tokens are represented in videos (top). We use this mapping to explicitly supervise a cross-modal attention head, learns to map related tokens across modalities (middle). In conditional generation, we use the same RoPE biases for cross-modal information in videos and action. This is the same for the trajectory modality.}
    \label{fig:details}
\end{figure}

\paragraph{Supervised multimodal attention.}
Human joints and the objects they interact with occupy identifiable locations in the video. In the hand--object setting, for example, consider a token encoding the wrist pose. Its 3D joint projects to a particular patch in the video, giving us a direct target for where this token should attend. For an object token, its 2D trajectory directly identifies the corresponding video patch. The flow loss supervises the velocity predicted for the wrist, but gives the head no direct indication of which patch contains it. We therefore add a head to the multi-head self-attention of a DiT block, as seen in Figure~\ref{fig:pipeline}, to learn such correspondences. We restrict this head to interactions between video and action tokens. With queries and keys following the token order in $Z_t$, we define the block mask
\begin{equation}
    B=\begin{pmatrix}
        -\infty & 0\\
        0 & -\infty
    \end{pmatrix}.
    \label{eq:mm-mask}
\end{equation}
The first diagonal block covers all video-to-video pairs and the second covers all action-to-action pairs. Let $Q$ and $K$ be the position-encoded queries and keys of this head, of width $d$. Applying the mask before the row-wise softmax gives
\begin{equation}
    \operatorname{softmax}_{\mathrm{row}}\!
    \left(\frac{QK^\top}{\sqrt d}+B\right)
    =
    \begin{pmatrix}
        0 & A_{V\to S}\\
        A_{S\to V} & 0
    \end{pmatrix}.
    \label{eq:mm-attention}
\end{equation}
Through $A_{V\to S}$, video tokens attend to action tokens. Through $A_{S\to V}$, action tokens attend to the corresponding video regions. We supervise the latter using projected hand joints and 2D object positions from the clean training sample. These annotations define the targets even when the corresponding modalities are noised. Let $j(i)$ be the index of the video patch containing the image location of action token $i$ at its frame time. For action tokens with a valid image location, we construct a target row over video patches $k$,
\begin{equation}
    Y_{ik}=\mathbf{1}\{k=j(i)\}.
    \label{eq:mm-target}
\end{equation}
The target selects a patch at a particular time. A patch at the same image coordinates in a different frame receives zero target weight. We supervise the corresponding post-softmax probabilities by
\begin{equation}
    \mathcal L_{\mathrm{attn}}
    =\mathcal L_{\mathrm{CE}}(A_{S\to V},Y),
    \label{eq:mm-attn-loss}
\end{equation}
where we compute cross-entropy over the video columns and average over the supervised action rows. Two action tokens assigned to the same patch each receive a target in their own row. We instead leave $A_{V\to S}$ unsupervised. We concatenate the output of the additional head with those of the other heads and learn a projection back to the width of the block input. We add the projected update to the incoming hidden state through the residual connection. An example of supervision is displayed in Figure~\ref{fig:details}.

\subsection{Generation modes}
\label{sec:mm-modes}

\paragraph{Randomized training.}
The same hand motion or object trajectory can be an output to recover from a video or an input that guides video generation. We train for both uses by varying which modality the denoiser observes. Predicting motion from appearance and appearance from motion encourages the same denoiser to learn correspondences that it can use when generating both jointly. Let $\mathcal M$ be the set of individually conditionable modalities (video, hand motion, and object trajectory). At each training iteration, we select one mode $c\in\{\varnothing\}\cup\mathcal M$ for the entire batch, giving each mode equal probability. With $c=\varnothing$, we generate all modalities jointly and use the same flow time $t$ for every modality of a sample. With $c=m$, we supply modality $m$ clean and noise the remaining modalities. The input for each modality is therefore
\begin{equation}
    \tilde x^{\,m}=
    \begin{cases}
        x_0^{\,m}, & m=c,\\
        x_t^{\,m}, & m\ne c .
    \end{cases}
    \label{eq:mm-conditions}
\end{equation}
We tokenize these inputs to obtain $Z_t$ in Eq.~\eqref{eq:mm-prediction}. The grouping into video and action tokens is common to all modes, but each condition can be supplied separately. For instance, when an object trajectory is given, $S_t$ contains both the clean object tokens and the noisy hand tokens. The denoiser then predicts the velocities of hand and video from the  input sequence. While our training supports also reconstructing motion from video, we use it as an auxiliary task only.

\paragraph{RoPE biasing for binding.}
The action-to-patch correspondence used for attention supervision also gives us a spatial cue during conditional training. When a token's image location is available from the supplied action modality, assigning it the position of the corresponding patch tells the denoiser where to use that information. Since the conditional and joint modes share the same denoiser, the associations learned with this cue can also guide joint generation. For joint generation, we follow EchoMotion~\cite{yang2025echomotion} and assign action tokens fixed spatial positions along a diagonal outside the video grid, while retaining their temporal indices. For conditional generation, we assign each supplied action token the same RoPE as its corresponding video patch. A supplied object trajectory gives us the image point directly. This helps binding information in the conditional generation.
As seen in Figure~\ref{fig:details}, every action token $i$ has a corresponding video patch $j(i)$. Let $\mathcal I_c$ index the action tokens supplied by $c$, whose patch indices are known before denoising. Let $R^V_j$ be the rotary transformation of video patch $j$. For each action token $i$, we use
\begin{equation}
    R_i(c)=
    \begin{cases}
        R^V_{j(i)}, & i\in\mathcal I_c,\\
        R(f_i,\mathbf d_i), & i\notin\mathcal I_c ,
    \end{cases}
    \label{eq:mm-rope}
\end{equation}
where $f_i$ is the token's temporal index and $\mathbf d_i$ its fixed off-grid spatial position. We apply $R_i(c)$ to the token's query and key. To obtain $j(i)$ on a patch grid of height $H$ and width $W$, we scale the normalized image coordinates $(x,y)$ to $((H-1)y,(W-1)x)$ in row--column order and select the integer patch index at $f_i$. For both hand and object tokens, this is the same index used for the attention target in Eq.~\eqref{eq:mm-target}. The two uses differ in what the model observes. During full generation, a wrist annotation can supervise the head even though the wrist token carries an off-grid position. During motion-conditioned generation, the supplied wrist trajectory gives us the patch index before denoising begins. We can therefore use that patch's RoPE at every step. When generating all modalities, the action tokens take the off-grid positions in Eq.~\eqref{eq:mm-rope}.

\subsection{Training and inference}
\label{sec:mm-inference}

\paragraph{Training.}
For each sampled mode $c$, we weight the flow-matching loss of each generated modality $m$ by $\lambda_m$ and the supervised attention loss by $\lambda_{\mathrm{attn}}$. We minimize
\begin{equation}
    \mathcal L =
    \sum_{\substack{m\in\mathcal M\\m\ne c}}
    \lambda_m\,\mathcal L_{\mathrm{FM}}^m
    + \lambda_{\mathrm{attn}}\,\mathcal L_{\mathrm{attn}} .
    \label{eq:mm-total}
\end{equation}
Each generated modality contributes one mean squared error, irrespective of its number of elements. The attention term updates the selected head and the features from which it computes its queries and keys.

\paragraph{Inference.}
In full generation, we set $c=\varnothing$, initialize all modalities from Gaussian noise, and integrate the predicted velocities from $t=1$ to $t=0$. We decode the video latent and read out the corresponding 3D hand motion and 2D object trajectory. We can perform both full synthesis, i.e., generating videos, 3D hand, and object trajectory simultaneously, or rely on conditioning. For conditional generation, we keep the supplied modality fixed throughout sampling and integrate only the remaining modalities. Given 3D hand motion, we synthesize both the video and the trajectory of the manipulated object. Given an object trajectory, we estimate the corresponding 3D hand motion and video.

\begin{figure*}[t]
    \centering
    \includegraphics[width=\linewidth]{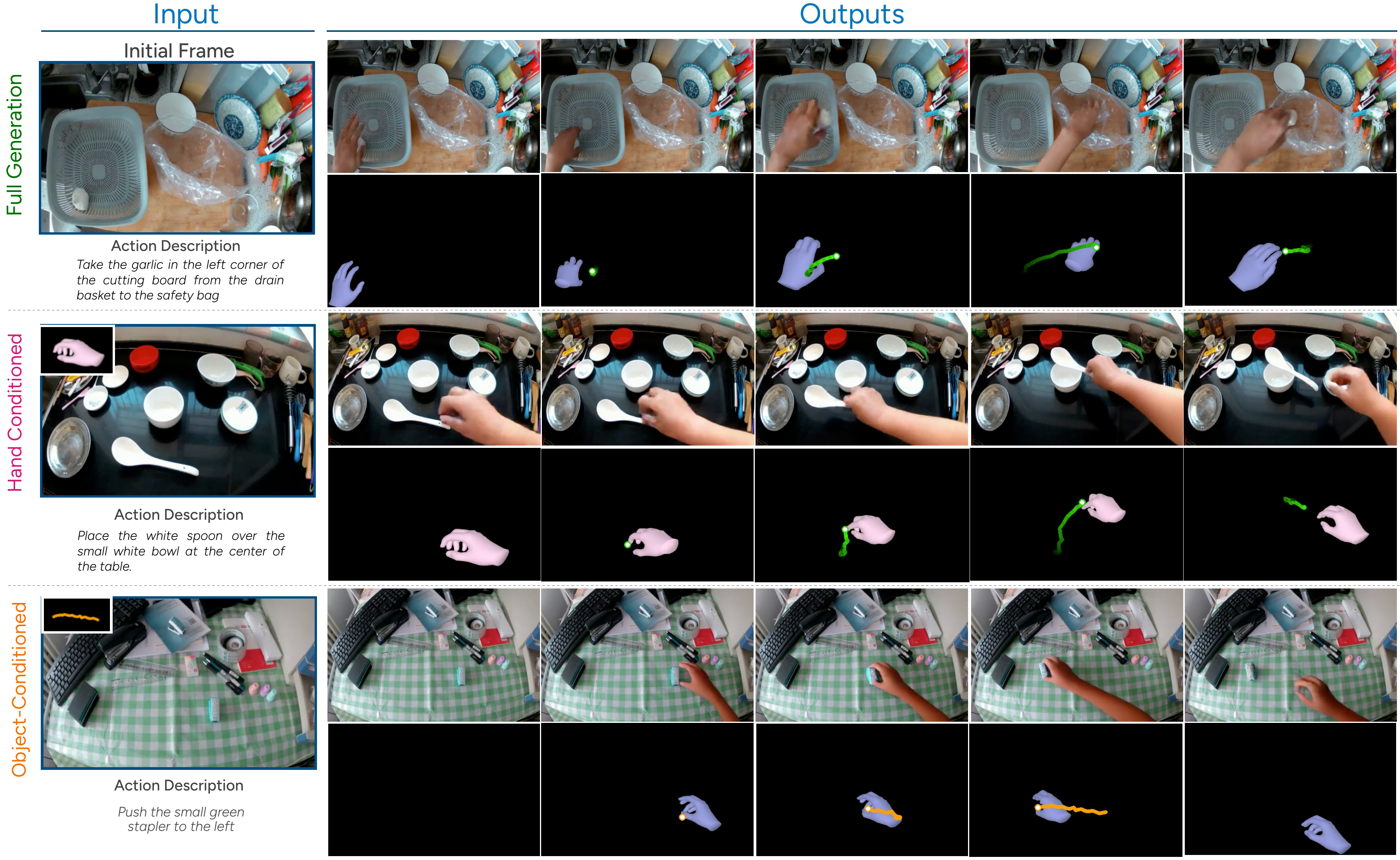}
    \caption{\textbf{Full and conditional generation examples.} Purple Hands and Green trajectories are generated, while the Pink hand and Orange trajectory are provided as conditions. The actions described by the prompt are reproduced by all modalities.}
    \label{fig:qualitatives}
\end{figure*}

\section{Experiments}\label{sec:experiments}
\subsection{Setup}
\paragraph{Datasets}
We use Taste-Rob~\cite{Zhao_2025_CVPR} as the video corpus for our egocentric video generation framework. It covers a wide range of egocentric hand-object interaction activities in different environments such as kitchen, office, dining table and others. We use approximately 10k videos for training and 200 samples for evaluation. Taste-Rob includes neither hand poses nor object trajectory annotations. Hence, we employ Wilor~\cite{potamias2024wilor} to obtain per-frame 3D hand meshes from each video frame, that we use for training. Similarly, for object trajectories we use HOI-DETR~\cite{darkhalil2026improvingevaluatinghandobjectinteraction} a hand-object and object-object interactions detector. To build our trajectories, we only use the position of the manipulated object.

\paragraph{Baselines}
We use different baselines depending on the task. Indeed, no existing model generates simultanously video, 3D hand, and object trajectory. For full generation, we compare with HandWorld~\cite{sun2026handworld} a 5B parameter model that performs joint generation of video and 3D Mano, and a finetuned Cosmos2.5-2B I2V model. For 3D hand Conditional Generation we compare against 4 available baselines. We use MaskI2V~\cite{li2025mask2ivinteractioncentricvideogeneration} testing two variants: MaskI2V(H) conditioning on hand masks only and MaskI2V(HO) which additionally uses object masks per frame. Please note that object mask supervision is stronger than trajectory. JointControlVideo~\cite{zhang2026controllableegocentricvideogeneration} is a 14B parameter model that enables explicit control using 3D hand joints. Additionally, we use the 3D Hand conditioning variant of HandWorld. For 2D-object trajectory conditioning, we use TORA~\cite{zhang2025tora}.
\begin{table*}[t]
\caption{\textbf{Full generation.}
All methods receive an initial image and a text prompt.
V, H, and O denote video, 3D hand motion, and object trajectories.
IQ/AQ denote imaging/aesthetic quality; SC/BC denote subject/background
consistency; MS denotes motion smoothness.
VBench scores are reported on a $0$--$1$ scale.
OAE/HAE denote object/hand agreement error.}
\label{tab:full_generation_results}
\centering
\footnotesize
\setlength{\tabcolsep}{3pt}
\renewcommand{\arraystretch}{1.08}
\begin{tabular*}{\textwidth}{@{\extracolsep{\fill}}lcc*{9}{c}@{}}
\toprule
\multirow{2}{*}{\textbf{Method}}
& \multirow{2}{*}{\textbf{Params.}}
& \multirow{2}{*}{\textbf{Outputs}}
& \multicolumn{5}{c}{\textbf{Video Quality}}
& \multicolumn{2}{c}{\textbf{I2V Alignment}}
& \multicolumn{2}{c}{\textbf{Motion Agreem.}} \\
\cmidrule(lr){4-8}
\cmidrule(lr){9-10}
\cmidrule(lr){11-12}
& & & IQ$\uparrow$ & AQ$\uparrow$ & SC$\uparrow$
& BC$\uparrow$ & MS$\uparrow$
& SC$\uparrow$ & BC$\uparrow$ & OAE$\downarrow$ & HAE$\downarrow$ \\
\midrule

Cosmos2.5-I2V
& 2B & V
& \underline{0.644} & 0.417 & \textbf{0.973}
& \underline{0.956} & 0.966
& 0.969 & 0.973 & -- & -- \\

HandWorld
& 5B & V, H
& 0.619 & \underline{0.457} & 0.963
& 0.953 & \textbf{0.995}
& \underline{0.977} & \underline{0.974} & -- & 0.044 \\

\methodname{} (ours)
& 2B & V, H, O
& \textbf{0.653} & \textbf{0.461} & \underline{0.972}
& \textbf{0.964} & \textbf{0.995}
& \textbf{0.987} & \textbf{0.988} & 25.22 & \textbf{0.028} \\
\bottomrule
\end{tabular*}
\end{table*}
\begin{table*}[t]
\caption{\textbf{Conditional generation.}
We compare with baselines under hand and object trajectory
conditioning, in addition to the initial image and text prompt.
Abbreviations follow Table~\ref{tab:full_generation_results}.
OE/HE measure adherence to the supplied object/hand condition.
MaskI2V (HO) additionally receives object masks. Overall, we report higher metrics for both video generation and co-generation consistency. Dashes indicate unreported or inapplicable metrics.}
\label{tab:conditional_results}
\centering
\footnotesize
\setlength{\tabcolsep}{2pt}
\renewcommand{\arraystretch}{1.08}
\begin{tabular*}{\textwidth}{@{\extracolsep{\fill}}lcc*{9}{c}@{}}
\toprule
\multirow{2}{*}{\textbf{Method}}
& \multirow{2}{*}{\textbf{Params.}}
& \multirow{2}{*}{\textbf{Outputs}}
& \multicolumn{5}{c}{\textbf{Video Quality}}
& \multicolumn{2}{c}{\textbf{I2V Alignment}}
& \multicolumn{2}{c}{\textbf{Motion Error}} \\
\cmidrule(lr){4-8}
\cmidrule(lr){9-10}
\cmidrule(lr){11-12}
& & & IQ$\uparrow$ & AQ$\uparrow$ & SC$\uparrow$
& BC$\uparrow$ & MS$\uparrow$
& SC$\uparrow$ & BC$\uparrow$
& OE$\downarrow$ & HE$\downarrow$ \\

\specialrule{0.4pt}{\aboverulesep}{0pt}
\rowcolor{gray!15}
\multicolumn{12}{c}{\textit{Hand-conditioned generation}} \\
\specialrule{0.4pt}{0pt}{\belowrulesep}

MaskI2V (H)
& 1.4B & V
& 0.660 & 0.457 & \underline{0.975}
& \underline{0.961} & 0.979
& 0.940 & 0.920
& -- & 0.042 \\

MaskI2V (HO)
& 1.4B & V
& 0.656 & 0.451 & 0.964
& 0.956 & 0.978
& 0.927 & 0.912
& -- &0.042 \\

JointControlVideo
& 14B & V
& 0.657 & 0.460 & 0.953
& 0.921 & 0.985
& 0.972 & 0.970
& -- & \textbf{0.028} \\

HandWorld
& 5B & V
& \textbf{0.670} & \underline{0.472} & 0.972
& 0.954 & \underline{0.991}
& \underline{0.985} & \textbf{0.980}
& -- & 0.044 \\

\methodname{} (ours)
& 2B & V, O
& \underline{0.667} & \textbf{0.475} & \textbf{0.979}
& \textbf{0.969} & \textbf{0.995}
& \textbf{0.988} & \textbf{0.980}
& -- & \underline{0.030} \\

\specialrule{0.4pt}{\aboverulesep}{0pt}
\rowcolor{gray!15}
\multicolumn{12}{c}{\textit{Object-trajectory-conditioned generation}} \\
\specialrule{0.4pt}{0pt}{\belowrulesep}

TORA
& 6.3B & V
& \textbf{0.679} & 0.456 & 0.944
& 0.945 & 0.988
& 0.947 & 0.963
& 58.89 & -- \\

\methodname{} (ours)
& 2B & V, H
& 0.664 & \textbf{0.476} & \textbf{0.979}
& \textbf{0.971} & \textbf{0.995}
& \textbf{0.970} & \textbf{0.981}
& \textbf{10.02} & -- \\
\bottomrule
\end{tabular*}
\end{table*}

\vspace{-4pt}
\paragraph{Video evaluation}
We evaluate the fidelity of our generated videos and actions using multiple quantitative metrics. We compute reference-free metrics on video quality. Specifically, we apply VBench-I2V~\cite{huang2024vbench++} to the held-out test set, reporting imaging quality (IQ), aesthetic quality (AQ), subject consistency (SC), background consistency (BC), motion smoothness (MS), and I2V subject and background consistency (I2V SC and I2V BC). For ablations, we compute Frechet Video Distance (FVD)~\cite{unterthiner2019towards} with respect to the ground truth videos, and PSNR, for signal quality.\looseness=-1

\vspace{-4pt}

\paragraph{Co-generation evaluation}
We evaluate cross-modal agreement and adherence to supplied motion conditions. We recover 3D hand joints and 2D object positions from each generated video using WiLoR~\cite{potamias2024wilor} and HOI-DETR~\cite{darkhalil2026improvingevaluatinghandobjectinteraction}, respectively. Hand Agreement Error (HAE) compares the recovered joints with those obtained from the generated MANO parameters, while Object Agreement Error (OAE) compares the detected positions with the generated trajectory. These metrics assess consistency between the generated video and motion. Hand Error (HE) and Object Error (OE) instead compare the same video-recovered quantities with the corresponding input conditions, measuring adherence to the supplied control. Hand metrics use RMSE between corresponding joint positions; object metrics use RMSE between corresponding 2D positions in pixels. We report HAE/OAE for full generation, HE/OAE for hand-conditioned generation, and OE/HAE for object-conditioned generation. For comparisons, agreement errors require baselines separately generated motion outputs.

\vspace{-5pt}
\paragraph{Training configuration}
\methodname is built using the image to video model Cosmos2.5-2B. To efficiently adapt the pre-trained backbone we use Low-Rank Adaptation (LoRA)~\cite{hu2021loralowrankadaptationlarge} with rank 64 applied to the attention and normalization layers, while the new input and output MLP layers for MANO and Object trajectories are trained from scratch. We train \methodname on 6 NVIDIA H100s. 

\subsection{Baseline comparisons}

\paragraph{Quantitative Evaluation}
We report quantitative results for full generation in Table~\ref{tab:full_generation_results}. Due to the limited availability of co-generation methods, we compare mainly with HandWorld, which uses 5B parameters, while our model has only 2B parameters. Additionally, we fine-tune the original Cosmos model on the same data, but only with the video modality, to evaluate the effects of multi-modal training. On VBench metrics, \methodname achieves the best performance, ranking first in all metrics except SC, where it ranks second. Additionally, our Hand Agreement Error is lower than that of HandWorld, indicating better synchronization between the video and hand modalities. It is not possible to compare OAE because HandWorld does not predict object trajectories. For conditional generation in Table~\ref{tab:conditional_results}, the trend is similar. Under 3D hand conditioning, we rank first in all VBench metrics except IQ, for which HandWorld ranks first (0.670), followed by \methodname (0.667). Most importantly, we achieve a Hand Error of 0.030, ranking second after JointControlVideo, which achieves 0.028 HE using $7\times$ as many parameters as \methodname (14B vs 2B). Under object trajectory conditioning, we outperform TORA on all VBench metrics except IQ and achieve a substantially lower Object Error (58.89/10.02 for TORA/ours). Overall, these results showcase the quality of our joint representation for videos, hands, and object trajectories.

\vspace{-2pt}
\paragraph{Qualitative Results}
Figure~\ref{fig:qualitatives} shows qualitative results of \methodname
across different actions and conditioning settings. Full generation
(first row) produces realistic videos together with consistent 3D hand
motion and object trajectories. When conditioning on 3D hand motion
(shown in pink, second row), the generated video and object trajectory
align with the supplied motion. Similarly, conditioning on an object
trajectory (third row) guides the generation of the corresponding video
and 3D hand motion. This setting could support the creation of
demonstrations for embodied AI: specifying an object's desired path
allows users to control the effect of an action, while \methodname
generates compatible hand motion and its visual realization.
These results illustrate how the learned joint representation connects
visual appearance, hand articulation, and object motion.

\subsection{Ablation studies}
\begin{figure}[t]
    \centering
    \includegraphics[width=\linewidth]{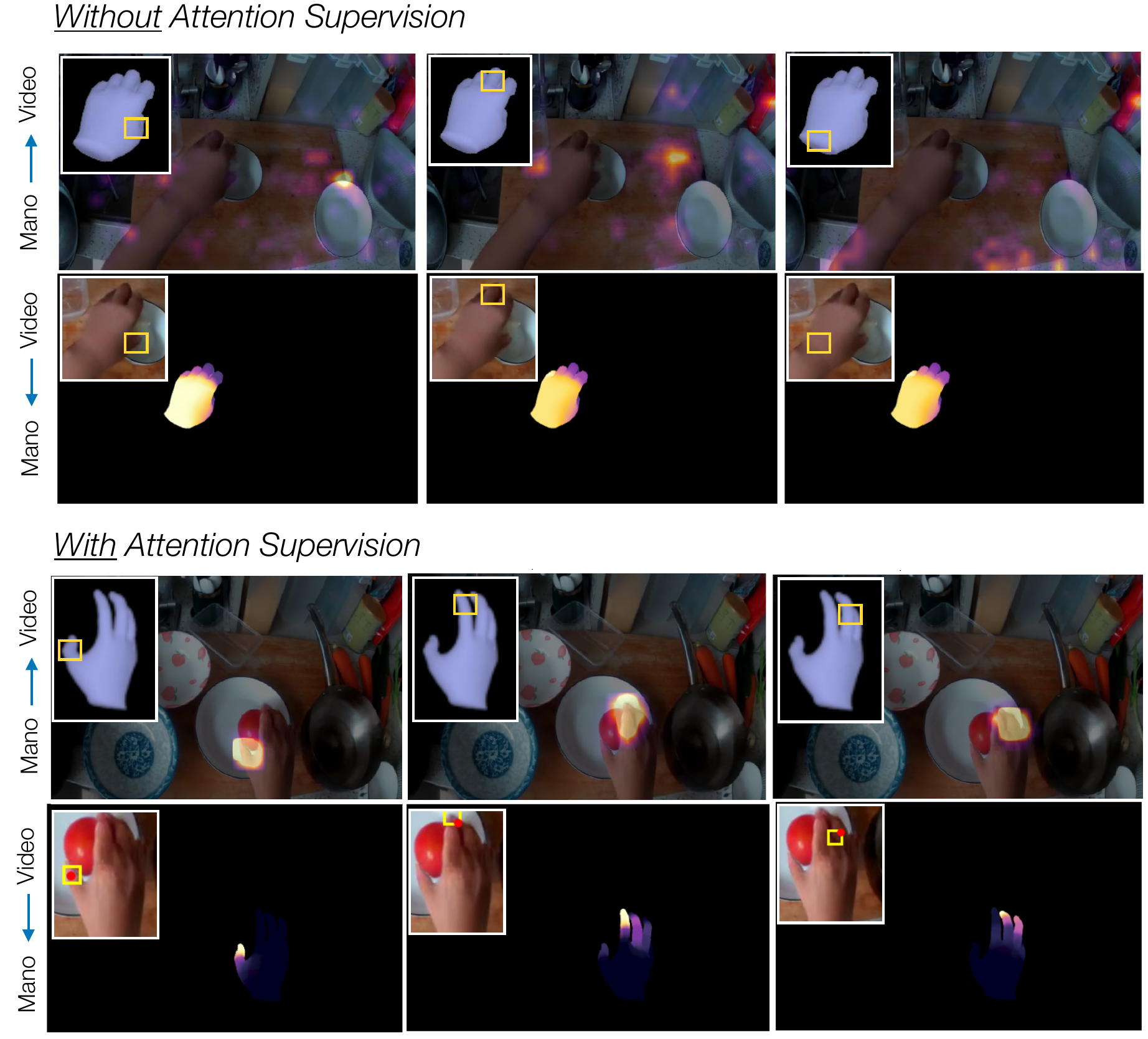}
    \caption{\textbf{Attention Maps.} We visualize the cross-modal attention maps between the HOI video and 3D Hand. They yellow rectangles show the source region/token for the attention mechanism.
    Heads without attention supervision (Top) show less localized cross-modal attention. With attention supervision (bottom), we learn a mapping between the joints of the 3D Hand and specific regions of the video that correspond to the hand.}
    \label{fig:attention}
\end{figure}

\paragraph{Architectural and training}
Table~\ref{tab:ablation} evaluates randomized training and supervised cross-modal attention under full, hand-conditioned and object-trajectory-conditioned generation. Without randomized training, each model is trained exclusively in the generation setting used at inference. Training across settings improves both video quality and cross-modal agreement, highlighting the benefit of learning these complementary tasks together. Attention supervision further strengthens alignment: combined with randomized training, it yields lower agreement error. For instance, for hand conditioning, we report OAE 24.24 (with) vs 28.34 (without). The generated hand motion and object trajectories, therefore, better match the interaction in the video. Although adding the attention supervision slightly increases FVD relative to randomized training alone, the improved agreement directly supports our goal of producing consistent video and motion through co-generation. 

\paragraph{Attention supervision effects}
Figure~\ref{fig:attention} visualizes the correspondences learned by cross-modal attention. The top row shows one unsupervised head attention, considering interactions between video and 3D hand tokens. These responses are diffuse, with limited localization to specific video regions or hand joints. In contrast, the supervised cross-modal head associates a queried hand joint with its corresponding location in the video. The reverse direction also captures meaningful correspondences: video patches containing fingers attend to the associated hand joints. This suggests that attention supervision complements the standard heads by learning explicit spatial correspondences between video and action tokens.

\paragraph{RoPE biasing}
Table~\ref{tab:rope-bias} evaluates the impact of conditional RoPE biasing. In hand-conditioned generation, enabling the bias reduces the reported HE from 0.045 to 0.030. Full-generation performance remains comparable, with a small increase in FVD and a slight improvement in HAE. These results highlight the benefit of assigning action tokens the RoPE positions of their corresponding video patches, helping the generated video follow the supplied hand motion.







\begin{table}[t]
\caption{\textbf{Ablation study.}
We study randomized training (Rand. Train.) and attention supervision
($\mathcal{L}_{\text{attn}}$) in each setup.
OE/HE denote object/hand motion error; OAE/HAE denote the corresponding
agreement errors. Our model benefits from our contributions.}
\label{tab:ablation}
\centering
\footnotesize
\setlength{\tabcolsep}{2pt}
\renewcommand{\arraystretch}{1.1}
\resizebox{\columnwidth}{!}{%
\begin{tabular}{@{}p{1pt}@{\hspace{2pt}}cc@{\hspace{6pt}}*{6}{c}@{}}
\toprule
& \multirow{2}{*}{\shortstack{\textbf{Rand.}\\\textbf{Train.}}}
& \multirow{2}{*}{\textbf{$\mathcal{L}_{\text{attn}}$}}
& \multicolumn{2}{c}{\textbf{Video}}
& \multicolumn{2}{c}{\textbf{Error}}
& \multicolumn{2}{c}{\textbf{Agreement}} \\
\cmidrule(lr){4-5}
\cmidrule(lr){6-7}
\cmidrule(lr){8-9}
& & & FVD$\downarrow$ & PSNR$\uparrow$
& OE$\downarrow$ & HE$\downarrow$
& OAE$\downarrow$ & HAE$\downarrow$ \\
\midrule

\multirow{4}{7pt}{\rotatebox[origin=c]{90}{\scriptsize Full}}
& $\times$ & $\times$
& 265.35 & 13.58 & -
& - & 46.72 & 0.043 \\
& $\times$ & $\checkmark$
& 240.46 & 21.18 & -
& - & \underline{29.68} & 0.043 \\
& $\checkmark$ & $\times$
& \textbf{151.76} & \underline{23.05} & -
& - & 31.69 & \underline{0.031} \\
& $\checkmark$ & $\checkmark$
& \underline{159.58} & \textbf{23.25} & -
& - & \textbf{25.22} & \textbf{0.028} \\
\midrule

\multirow{4}{7pt}{\rotatebox[origin=c]{90}{\scriptsize Hand cond.}}
& $\times$ & $\times$
& 132.60 & 15.43 & -
& 0.032 & 34.07 & - \\
& $\times$ & $\checkmark$
& 73.53 & 26.90 & -
& 0.034 & \underline{26.79} & - \\
& $\checkmark$ & $\times$
& \textbf{64.5} & \underline{27.22} & -
& \textbf{0.029} & 28.34 & - \\
& $\checkmark$ & $\checkmark$
& \underline{69.66} & \textbf{27.23}
& -
& \underline{0.030} & \textbf{24.24} & - \\
\midrule

\multirow{4}{7pt}{\rotatebox[origin=c]{90}{\scriptsize Obj. cond.}}
& $\times$ & $\times$
& 163.73 & 15.05 & 22.34
& - & - & 0.055 \\
& $\times$ & $\checkmark$
& 124.66 & 24.95 & 15.32
& - & - & 0.043 \\
& $\checkmark$ & $\times$
& \textbf{107.53} & \underline{25.38} & \underline{13.02}
& -
& - & \underline{0.030} \\
& $\checkmark$ & $\checkmark$
& \underline{108.97} & \textbf{25.44} & \textbf{10.02}
& -
& - & \textbf{0.028} \\
\bottomrule
\end{tabular}%
}
\end{table}

\begin{table}[t]
    \centering
    \small
    \setlength{\tabcolsep}{6pt}
    \renewcommand{\arraystretch}{1.25}
    \caption{\textbf{Effect of RoPE bias.}
    With RoPE bias, hand-conditioned generation is significantly better, proving the improved learning of the two modalities.}
    \label{tab:rope-bias}
    \resizebox{\columnwidth}{!}{%
    \begin{tabular}{@{}c@{\hspace{4pt}}lcc|cc@{}}
        \toprule
        & \multirow{2}{*}{\textbf{Method}}
        & \multicolumn{2}{c|}{{\textit{Full}}}
        & \multicolumn{2}{c}{{\textit{Hand-conditioned}}} \\
        & & \textbf{FVD}$\downarrow$ & \textbf{HAE}$\downarrow$
          & \textbf{FVD}$\downarrow$ & \textbf{HE}$\downarrow$ \\
        \midrule

        & w/o RoPE bias
        & \textbf{157.78} & 0.029 & 136.39 & 0.045\\
        & w/ RoPE bias
        & 159.58 & \textbf{0.028} & \textbf{69.66} & \textbf{0.030} \\
        \bottomrule
    \end{tabular}%
    }

\end{table}
\section{Conclusions}\label{sec:conclusions}
We presented HOIDirector, a single diffusion transformer that jointly generates egocentric video, 3D hand motion, and 2D object trajectories. The same model also supports conditional generation: either hand motion or an object trajectory can guide video synthesis while the model infers the complementary motion. During joint denoising, hand and object motion guide the evolving video, while visual cues from the video inform both motion estimates. To keep the modalities aligned, we supervise attention between video and motion tokens. During conditional generation, we also assign each conditioning motion token the rotary position of its corresponding video patch. Our ablations show that this spatial alignment helps the hands in the generated video follow the supplied motion more closely. Across joint and conditional generation, our experiments show that HOIDirector produces high-fidelity videos in which the visible interaction agrees with the predicted motion and trajectories.

\section*{LLM Usage Statement}
We used OpenAI Codex and Anthropic Claude/Claude Code throughout development to assist with literature exploration, implementation and debugging of model and baseline code, data-processing and experiment scripts, and analysis of experimental outputs.
These tools also assisted with drafting and revising manuscript text and with designing and implementing paper diagrams and visualizations.
The authors retain responsibility for the methods, code, experimental results, citations, and final manuscript.
{
    \small
    \bibliographystyle{ieeenat_fullname}
    \bibliography{main}
}

\clearpage
\maketitlesupplementary

We encourage readers to check the qualitative
video samples in the project page attached in supplementary materials. Here, we provide additional elements for easing the understanding of our work. Specifically, we first provide implementation details and limitations in Section~\ref{sec:supp-details}, and we provide additional experiments in Section~\ref{sec:supp-exps}.

\section{Additional details}
\label{sec:supp-details}

\begin{figure}[t]
    \centering
    \includegraphics[width=\linewidth]{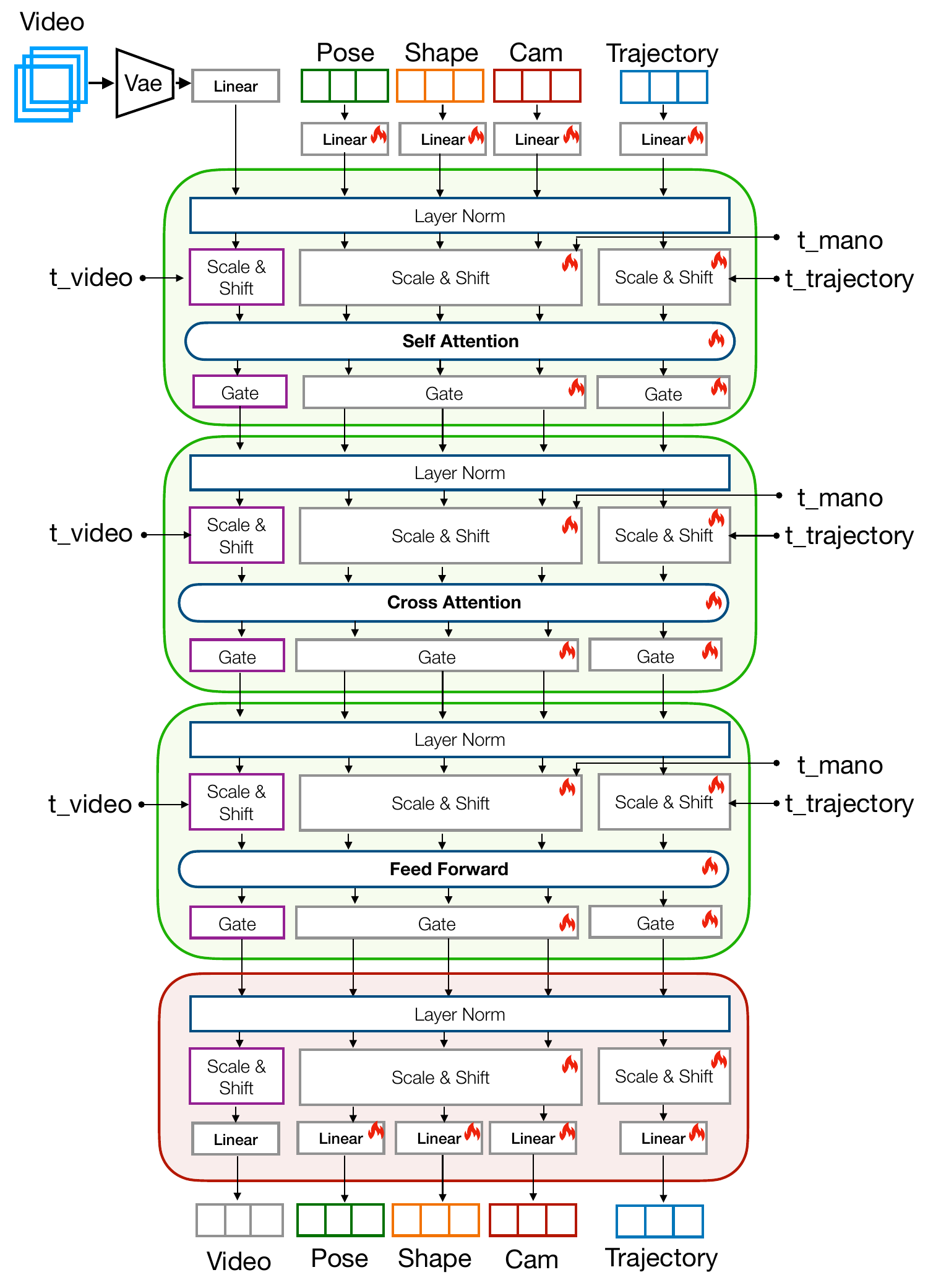}
    \caption{\textbf{\methodname Architecture.} The cosmos2.5 architecture uses repeated blocks of self-attention, cross-attention and feed-forward MLP layers. We adapt it to process multiple modalities for full and conditional generation.}
    \label{fig:full-arc}
\end{figure}

\paragraph{Architecture}
In Figure~\ref{fig:full-arc}, we provide a visualization of the complete architecture, adapted from Cosmos2.5-2B to build \methodname. For each new modality, we add input and output projections that are trained from scratch (Linear). Additionally, we add independent adaptive layer normalizations (scale, shift, gate) that receive their respective timesteps ($t$) for each modality, which, in addition to the self- and cross-attention layers, are trained using LoRA modules with rank 64. We keep the pretrained adaptive normalization parameters for the video modality frozen, with the aim of preserving the backbone's learned video modulation while adapting it to the additional modalities. We train \methodname for 4 epochs using a learning rate of $2^{-11}$ and a weight decay of 0.001. 

\paragraph{Limitations}
Although HOIDirector encourages alignment between video, hand motion, and object trajectories, it does not explicitly enforce physical constraints such as valid contact or collision avoidance. Furthermore, 2D object trajectories provide limited information about depth and object orientation, leaving these aspects of the interaction to be inferred by the model. Extending the framework to richer 3D object representations and explicit contact constraints is a promising direction for improving physical consistency. Currently, our implementation supports a single hand, the architecture could be extended to bimanual interactions by incorporating an additional set of hand tokens; we leave the training and evaluation of this extension to future work.

\section{Additional experiments}
\label{sec:supp-exps}
\paragraph{Motion Generation from Video}

\begin{figure*}[t]
    \centering
    \includegraphics[width=\textwidth]{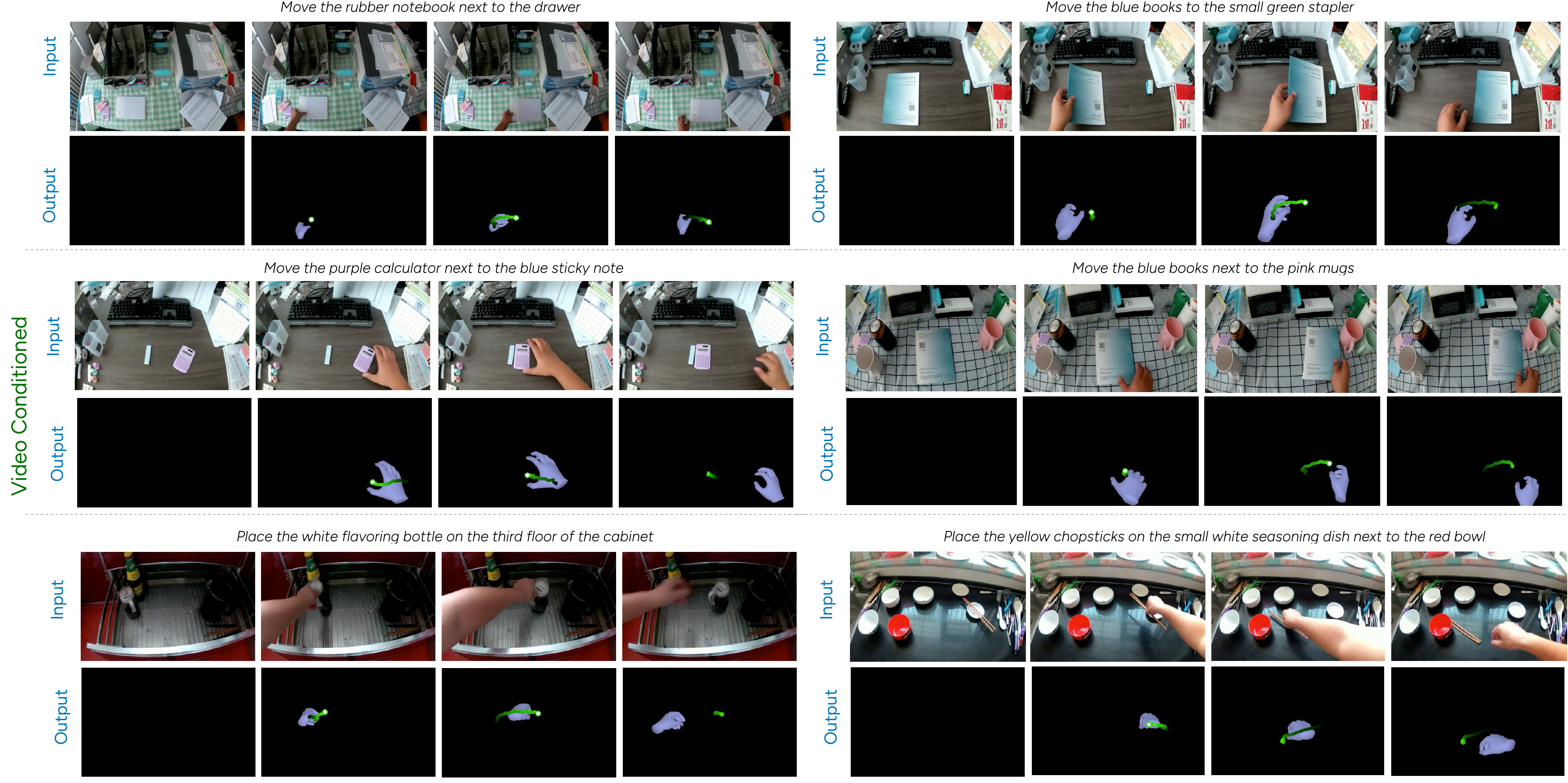}
    \caption{\textbf{Video Conditioned Examples.} Our training supports also the auxiliary task of reconstructing motion from video.}
    \label{fig:videocond}
\end{figure*}

As an auxiliary task, \methodname also supports reconstructing motion from video. Given an input video and a text prompt, the model generates the corresponding 3D hand motion and 2D object trajectory. In this setting, the video provides visual context for inferring how the hand and object move throughout the interaction. This capability complements motion-conditioned video generation by allowing information to flow in the opposite direction within the same model. Figure~\ref{fig:videocond} presents qualitative examples of the reconstructed hand motions and object trajectories for different manipulation tasks.

\paragraph{OOD Generalization}
\label{sec:Additional-Details}

To assess out-of-distribution generalization, we evaluate HOIDirector on Egodex, which focuses on diverse and dexterous manipulations. Following~\cite{zhang2026controllableegocentricvideogeneration}, we randomly picked 30 sequences from EgoDex~\cite{hoque2026egodexlearningdexterousmanipulation}, providing an initial image and a text prompt for full generation. As shown in Table~\ref{tab:full_generation_OODresults}, HOIDirector achieves competitive video quality and image-to-video alignment, obtaining the highest background consistency and motion smoothness scores under video quality and matching the best background consistency score under image-to-video alignment. HOIDirector also achieves lower hand agreement error (HAE). This indicates closer agreement between the generated 3D hand motion and the hand motion recovered from the generated video. These results suggest that the model can transfer to unseen data while jointly generating video, 3D hand motion, and object trajectories. Note that HandWorld is trained on EgoDex, so this evaluation is out-of-distribution for HOIDirector but not for HandWorld.
To the best of our knowledge, HandWorld is among the most recent and directly comparable methods. We include it as a closely related baseline that supports both video and 3D hand motion generation, enabling comparison of visual quality and cross-modal motion agreement

We further evaluate out-of-distribution generalization under hand-conditioned generation on EgoDex. As shown in Table~\ref{tab:conditional_results}, HOIDirector achieves the highest subject consistency, background consistency, and motion smoothness scores under video quality, while maintaining competitive image-to-video alignment. With only 2B parameters, is competitive with the 14B JointControlVideo. Although the 5B HandWorld achieves higher image and aesthetic quality and image-to-video alignment, considering this model was trained on EgoDex, therefore, this evaluation is out-of-distribution for HOIDirector but not for HandWorld. These results demonstrate that HOIDirector can generalize its capabilities to unseen data.

\begin{table*}[t]
\caption{\textbf{Full generation - OOD on EGODEX.}
All methods receive an initial image and a text prompt.
V, H, and O denote video, 3D hand motion, and object trajectories.
\colorbox{yellow!20}{HandWorld} is trained on EgoDex.}
\label{tab:full_generation_OODresults}
\centering
\footnotesize
\setlength{\tabcolsep}{3pt}
\renewcommand{\arraystretch}{1.08}
\begin{tabular*}{\textwidth}{@{\extracolsep{\fill}}lcc*{9}{c}@{}}
\toprule
\multirow{2}{*}{\textbf{Method}}
& \multirow{2}{*}{\textbf{Params.}}
& \multirow{2}{*}{\textbf{Outputs}}
& \multicolumn{5}{c}{\textbf{Video Quality}}
& \multicolumn{2}{c}{\textbf{I2V Alignment}}
& \multicolumn{2}{c}{\textbf{Motion Agreem.}} \\
\cmidrule(lr){4-8}
\cmidrule(lr){9-10}
\cmidrule(lr){11-12}
& & & IQ$\uparrow$ & AQ$\uparrow$ & SC$\uparrow$
& BC$\uparrow$ & MS$\uparrow$
& SC$\uparrow$ & BC$\uparrow$ & OAE$\downarrow$ & HAE$\downarrow$ \\
\midrule

Cosmos2.5-I2V
& 2B & V
& 0.691 & \underline{0.438} & \textbf{0.965}
& \underline{0.954} & 0.986 
& \underline{0.970} & \textbf{0.979} & -- & -- \\

HandWorld
& 5B & V, H
& \cellcolor{yellow!20}\textbf{0.736} & \cellcolor{yellow!20}\textbf{0.477} & \cellcolor{yellow!20}0.947
& \cellcolor{yellow!20}0.946 & \cellcolor{yellow!20}\underline{0.993}
& \cellcolor{yellow!20}\textbf{0.973} & \cellcolor{yellow!20}0.972 & \cellcolor{yellow!20}-- & \cellcolor{yellow!20}0.042 \\

\methodname{} (ours)
& 2B & V, H, O
& \underline{0.693} & \underline{0.438} & \underline{0.960}
& \textbf{0.955} & \textbf{0.996}
& 0.968 & \textbf{0.979} & 23.12 & \textbf{0.021} \\
\bottomrule
\end{tabular*}
\end{table*}

\begin{table*}[t]
\caption{\textbf{Conditional generation -- OOD on EgoDex.}
We compare with baselines under hand and object trajectory
conditioning, in addition to the initial image and text prompt.
\colorbox{yellow!20}{HandWorld} is trained on EgoDex.}
\label{tab:conditional_results}
\centering
\footnotesize
\setlength{\tabcolsep}{2pt}
\renewcommand{\arraystretch}{1.08}
\begin{tabular*}{\textwidth}{@{\extracolsep{\fill}}lcc*{9}{c}@{}}
\toprule
\multirow{2}{*}{\textbf{Method}}
& \multirow{2}{*}{\textbf{Params.}}
& \multirow{2}{*}{\textbf{Outputs}}
& \multicolumn{5}{c}{\textbf{Video Quality}}
& \multicolumn{2}{c}{\textbf{I2V Alignment}}
& \multicolumn{2}{c}{\textbf{Motion Error}} \\
\cmidrule(lr){4-8}
\cmidrule(lr){9-10}
\cmidrule(lr){11-12}
& & & IQ$\uparrow$ & AQ$\uparrow$ & SC$\uparrow$
& BC$\uparrow$ & MS$\uparrow$
& SC$\uparrow$ & BC$\uparrow$
& OE$\downarrow$ & HE$\downarrow$ \\

\specialrule{0.4pt}{\aboverulesep}{0pt}
\rowcolor{gray!15}
\multicolumn{12}{c}{\textit{Hand-conditioned generation}} \\
\specialrule{0.4pt}{0pt}{\belowrulesep}

MaskI2V (H)
& 1.4B & V
& 0.679 & 0.433 & 0.929
& 0.942 & 0.986
& 0.925 & 0.925
& -- & 0.045 \\

MaskI2V (HO)
& 1.4B & V
& 0.646 & 0.423 & 0.900
& 0.923 & 0.982
& 0.904 & 0.904
& -- & 0.045 \\

JointControlVideo
& 14B & V
& \underline{0.689} & \underline{0.450} & 0.931
& 0.932 & 0.992
& \underline{0.965} & 0.965
& -- & \textbf{0.030} \\

HandWorld
& 5B & V
& \cellcolor{yellow!20}\textbf{0.725} & \cellcolor{yellow!20}\textbf{0.470} & \cellcolor{yellow!20}\underline{0.947}
& \cellcolor{yellow!20}\underline{0.946} & \cellcolor{yellow!20}\underline{0.994}
& \cellcolor{yellow!20}\textbf{0.974} & \cellcolor{yellow!20}\textbf{0.975}
& \cellcolor{yellow!20}-- & \cellcolor{yellow!20}\underline{0.032} \\

\methodname{} (ours)
& 2B & V, O
& 0.682 & 0.445 & \textbf{0.957}
& \textbf{0.956} & \textbf{0.995}
& 0.960 & \underline{0.971}
& -- & 0.036 \\
\bottomrule
\end{tabular*}
\end{table*}

\begin{figure*}[p]
    \centering
    \includegraphics[
        width=\textwidth,
        height=0.40\textheight,
        keepaspectratio
    ]{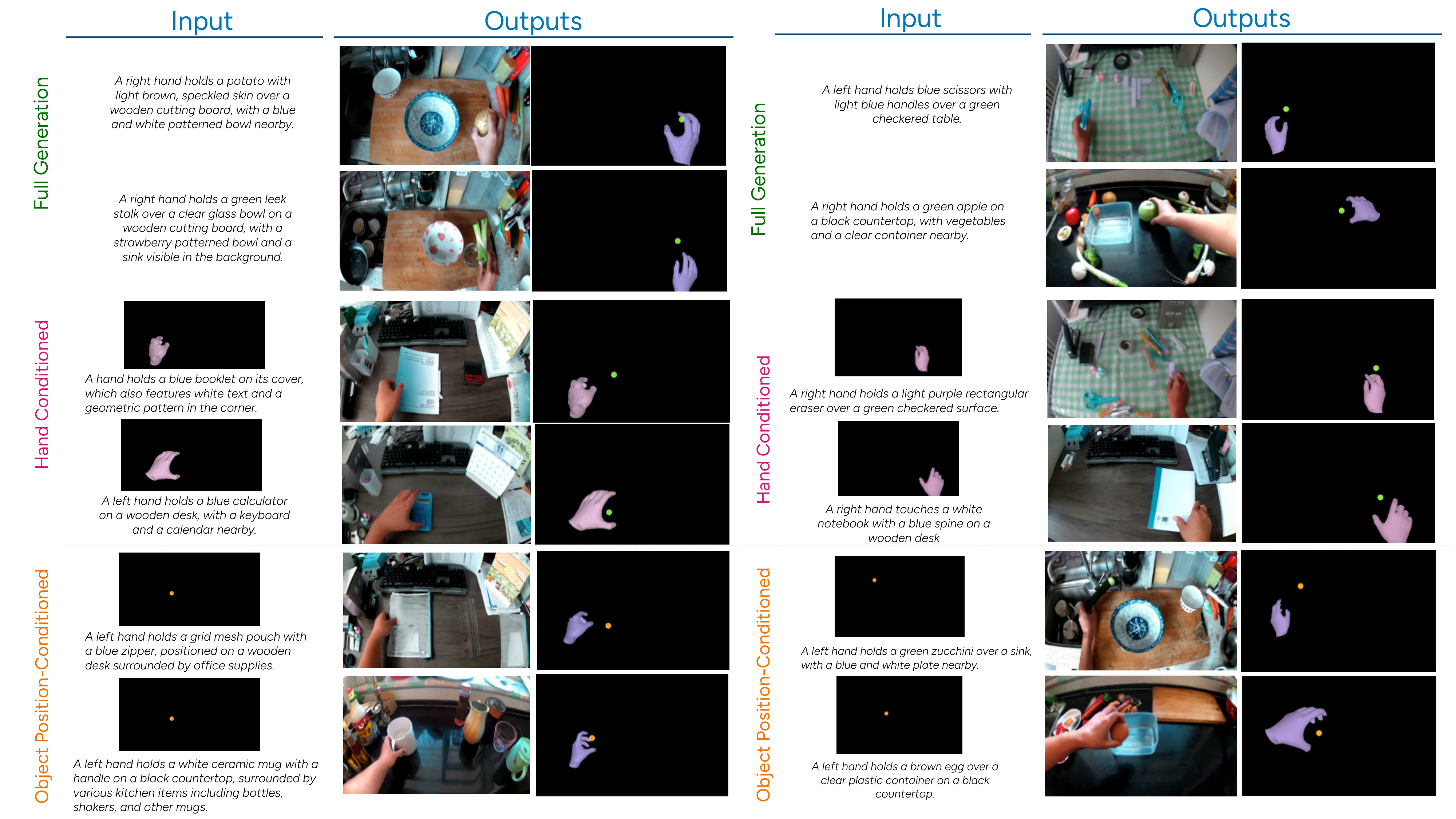}
    \caption{\textbf{Text-to-Image Model.}
    Joint and conditional generation of images, 3D hand poses,
    and object positions using our adapted text-to-image model.}
    \label{fig:text2image}

    \vspace{1em}

    \includegraphics[
        width=\textwidth,
        height=0.40\textheight,
        keepaspectratio
    ]{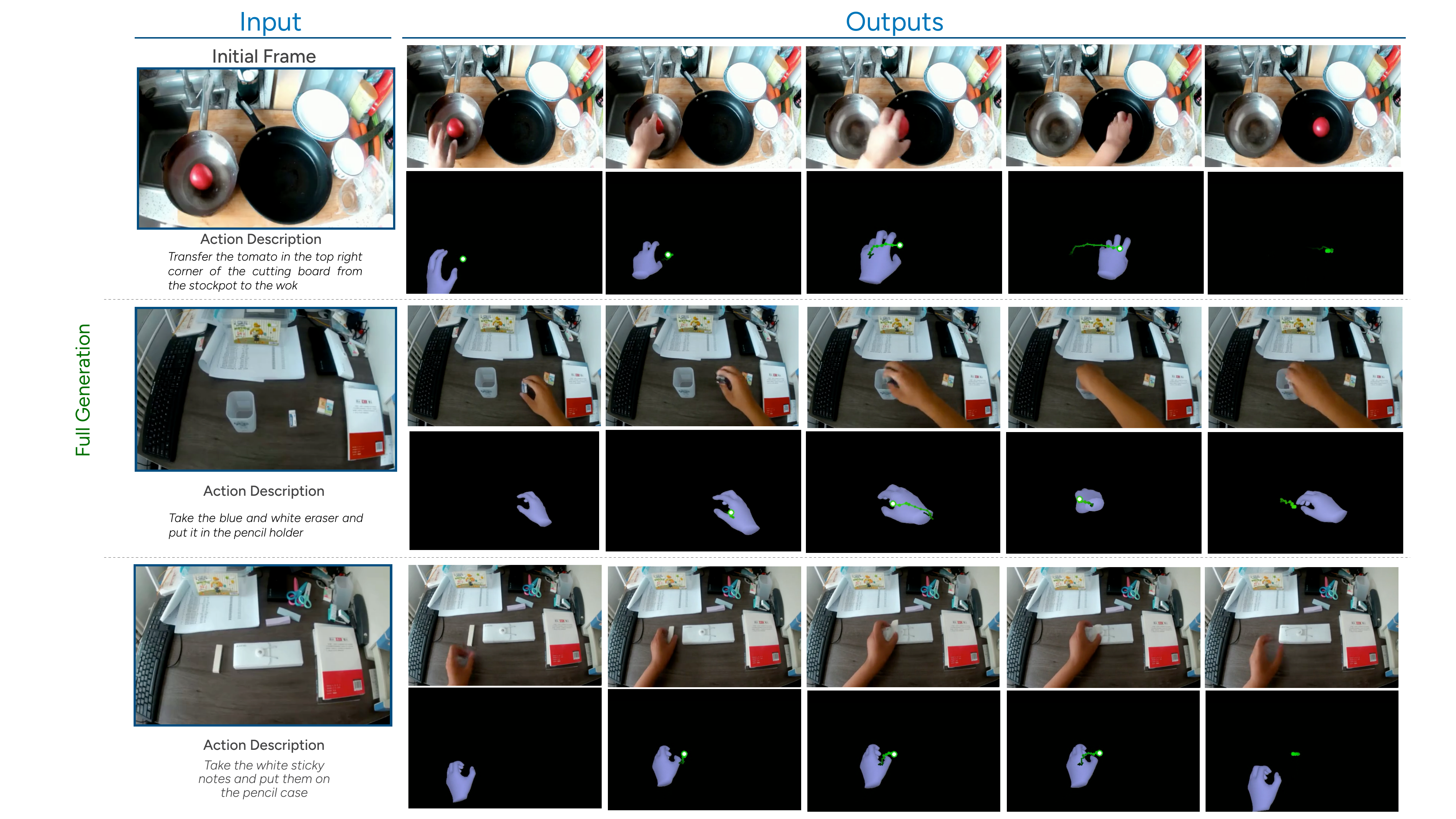}
    \caption{\textbf{Additional Joint Generation Examples.}
    Given an initial image and a text prompt, HOIDirector jointly
    generates video, 3D hand motion, and 2D object trajectories.}
    \label{fig:extra_joint}
\end{figure*}

\paragraph{Text-to-Image Model}
To examine whether our alignment mechanism extend beyond video generation, we follow the same implementation from \methodname and adapt the Cosmos-Predict2-2B Text-to-Image model to possess the same capabilities for full and conditional generation. Specifically, for full generation, this model receives a text prompt as input and generates an image, a 3D hand, and the object's position in the frame; for conditional generation, it receives either a 3D Hand or the object's position and generates the other modalities as output. We use the same learning rate and weight decay as our original model. The qualitative examples in Figure~\ref{fig:text2image} show that the approach also supports joint and conditional generation of images, 3D Hand poses and object positions, suggesting that its applicability can extend beyond temporal sequences.


\begin{figure*}[p]
    \centering
    \includegraphics[
        width=\textwidth,
        height=0.40\textheight,
        keepaspectratio
    ]{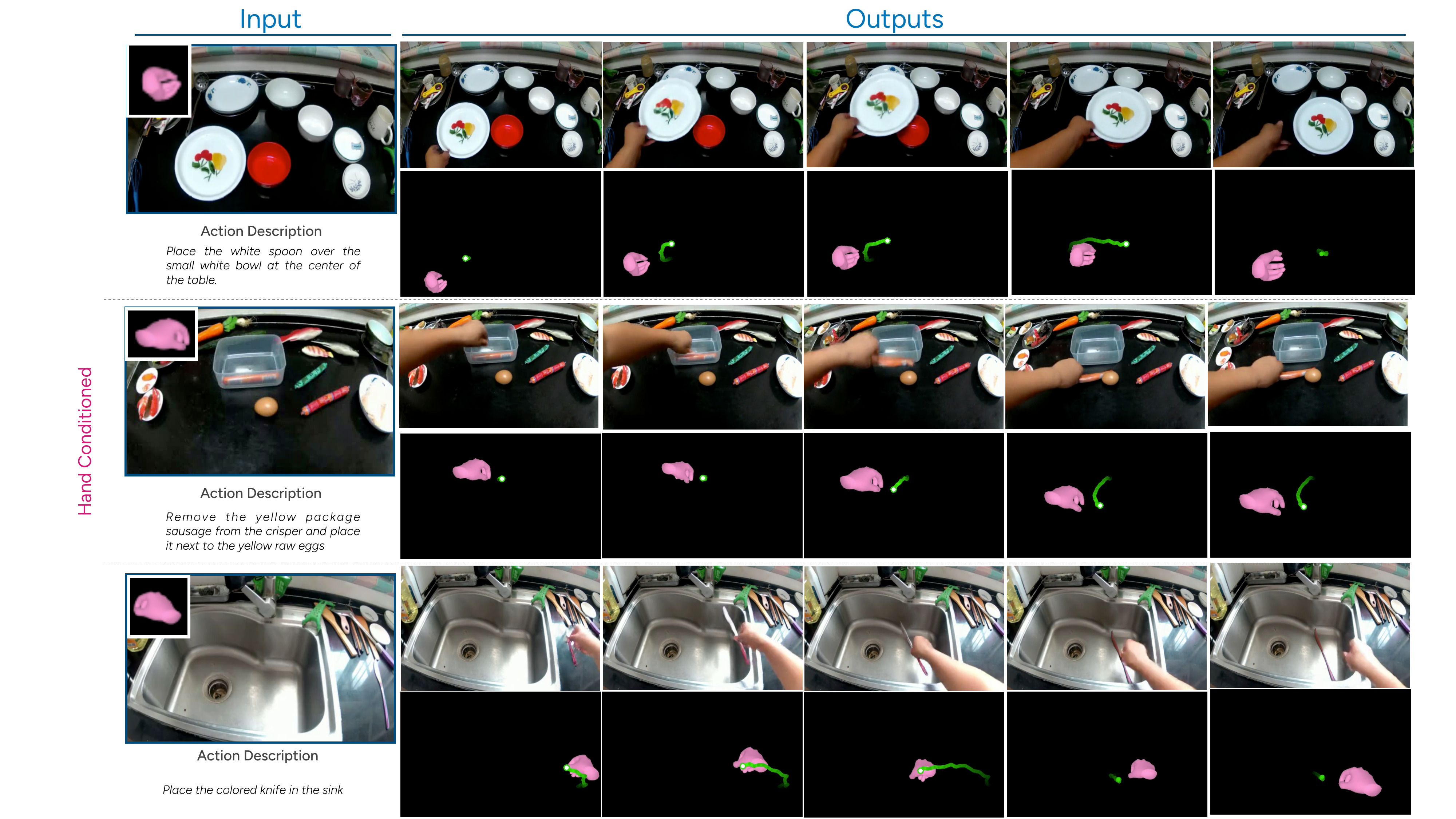}
    \caption{\textbf{Additional Hand-Conditioned Generation Examples.}
    Given 3D hand motion as a condition, HOIDirector generates
    the corresponding video and 2D object trajectories.}
    \label{fig:extra_hand}

    \vspace{1em}

    \includegraphics[
        width=\textwidth,
        height=0.40\textheight,
        keepaspectratio
    ]{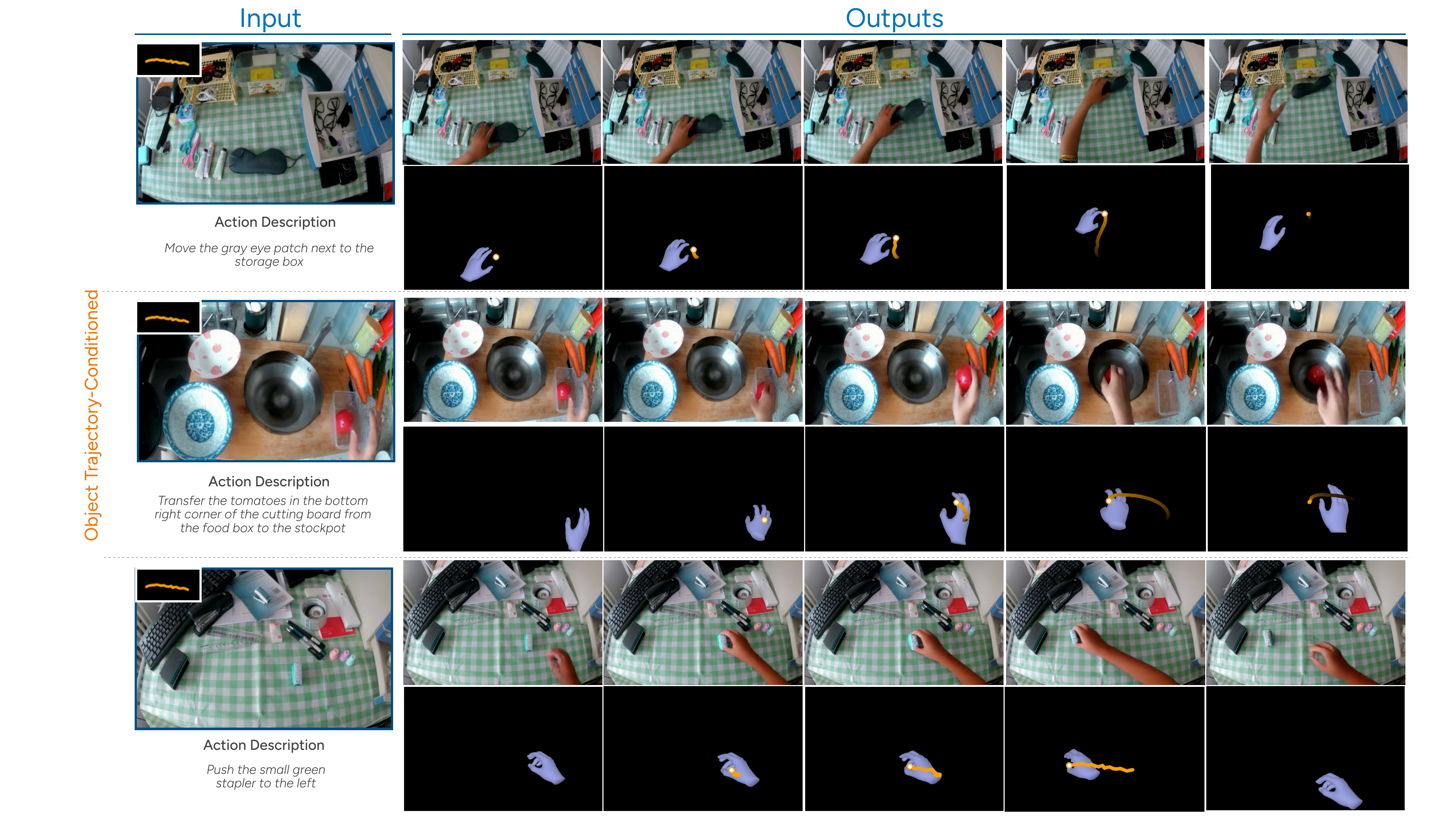}
    \caption{\textbf{Additional Object-Trajectory-Conditioned
    Generation Examples.}
    Given a 2D object trajectory as a condition, HOIDirector
    generates the corresponding video and 3D hand motion.}
    \label{fig:extra_object}
\end{figure*}

\paragraph{Additional Qualitative Examples}
\label{sec:Add_qualitatives}
Figures~\ref{fig:extra_joint},~\ref{fig:extra_hand},~\ref{fig:extra_object} present additional results across three generation settings: full generation, hand-conditioned generation, and object-trajectory-conditioned generation. Each example shows the input image and action description alongside the generated video and corresponding motion outputs. The examples cover a range of objects, scenes, and manipulation tasks. In full generation, HOIDirector jointly synthesizes the video, 3D hand motion, and 2D object trajectory from the initial image and text prompt. Under hand conditioning, the supplied hand motion guides the generation of the video and object trajectory. Conversely, object-trajectory conditioning leaves the model to infer the hand motion needed to carry out the specified object movement while depicting the interaction in the video. The paired visualizations allow inspection of how the generated hand poses and object paths correspond to the interactions depicted across frames, illustrating the model's behavior under different forms of motion control.







\end{document}